\documentclass{article}
\usepackage{spconf,amsmath,amssymb,graphicx,booktabs,iftex}
\ifXeTeX\usepackage{fontspec}\else\usepackage{times}\fi
\usepackage{enumitem}
\setlist{nosep, leftmargin=14pt}

\title{Automatic Head-to-MRI Registration for TMS Neuronavigation from Multi-view RGB-D}

\name{\begin{tabular}{c}Jiaming Zhang$^{1}$, Boxun Hu$^{1}$, Rishik Puli$^{2}$, Ping Lu$^{4}$,\\
Yihao Liu$^{1}$, Mehran Armand$^{1,2,3}$, Amir Kheradmand$^{2}$\end{tabular}}
\address{$^{1}$Johns Hopkins University, Baltimore, MD, USA \\
$^{2}$Johns Hopkins Medicine, Baltimore, MD, USA \\
$^{3}$University of Arkansas, Fayetteville, AR, USA \\
$^{4}$University of California Irvine, Irvine, CA, USA }
\begin{document}
\maketitle

\begin{abstract}
Neuronavigation is an image-guided technique that uses three-dimensional anatomical information, typically derived from an individual’s MRI, to localize brain regions and guide procedures with spatial precision. A critical step is co-registration, which aligns the individual’s physical head with the MRI-derived anatomical model. In navigated and robotic transcranial magnetic stimulation (TMS), this process typically requires an operator to manually identify and digitize predefined anatomical landmarks and scalp surface points using a tracked stylus, a time-consuming procedure that can account for up to 30\% of the session. Here we propose  an automated, contactless co-registration workflow based on multi-view RGB-D:
calibrated cameras capture the head surface, detected facial landmarks provide initial alignment, and a
robust multi-scale iterative closest point (ICP) algorithm registers the head surface to the MRI-derived skin mesh, without operator intervention or skin contact. Following registration, a tracked optical head marker helps to maintain the spatial alignment, as in conventional neuronavigation. Validation using a phantom mounted on a linear stage demonstrated displacement recovery accuracy within 1.7 \,mm and 1.2 degrees. In simulations, the mean TMS target localization error was 1.4 mm for the proposed method, compared with 2.4 mm for purely markerless tracking, increasing to 3.8 mm for the latter under partial head occlusion. These findings support the feasibility of automated, contactless MRI-to-head co-registration for improving the efficiency and accuracy of neuronavigated procedures.
\end{abstract}

\begin{keywords}
Transcranial magnetic stimulation, neuronavigation, patient-to-image registration \vspace{-6pt}
\end{keywords}

\section{Introduction}
\label{sec:intro}

Neuronavigation is an image-guided technique that uses three-dimensional anatomical information, typically derived from an individual’s MRI, to identify brain regions and guide procedures with spatial precision. It is widely used in neurosurgery, functional brain mapping, and noninvasive brain stimulation, including transcranial magnetic stimulation (TMS). A critical step is co-registration, which aligns the individual’s physical head with the MRI-derived anatomical model, enabling real-time tracking of instruments relative to underlying brain structures. Accurate co-registration is particularly important in TMS, where stimulation outcomes depend on precise coil positioning and orientation relative to the targeted cortical region. Even small angular deviations of a few degrees during motor cortex stimulation can substantially reduce or abolish motor-evoked potentials \cite{seyed2026alignment}. In TMS systems equipped with neuronavigation or robotic guidance \cite{goetz2019robotic,liu2025imageguided}, an optical reflective marker attached to the subject’s head enables continuous tracking of head position and orientation, while head-to-MRI co-registration allows the TMS coil to be precisely localized relative to the individual’s brain anatomy. Combining paired-point registration, which aligns corresponding anatomical landmarks on the head and MRI, with surface-based refinement using additional scalp points achieves a point-to-surface root mean square error (RMSE) below 2\,mm \cite{noirhomme2004registration}. However, simulations indicate that
coregistration and tracking errors are a major source of target localization error, which in
turn affects coil placement and the motor outcome \cite{nieminen2022accuracy}.

\begin{figure*}[ht]
\centering
\includegraphics[width=\linewidth]{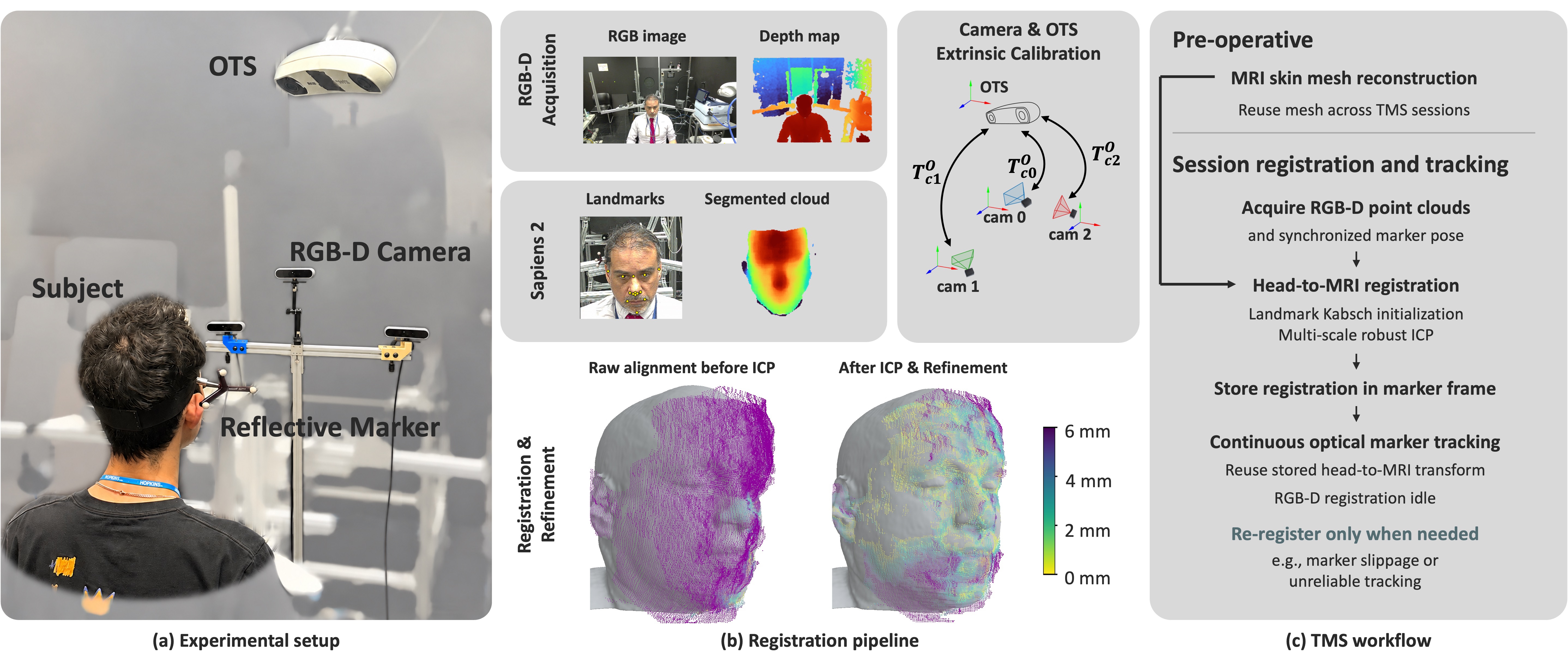}
\caption{Automatic head-to-MRI registration for TMS neuronavigation. (a) Experimental setup with three RGB-D cameras, an optical tracking system (OTS), and a reflective marker attached to the head. (b) Registration pipeline: RGB-D acquisition, facial landmark detection, head point cloud segmentation, and camera-to-OTS calibration. Landmark-based Kabsch initialization followed by multi-scale robust ICP aligns the head surface with the MRI-derived skin mesh. (c) Proposed workflow: the skin mesh is reconstructed once before the first session and reused across sessions. Registration is performed once at session setup and stored in the head-marker frame. Optical marker tracking then maintains the head-to-MRI mapping, with re-registration triggered only when needed, such as after marker slippage or unreliable tracking.}
\label{fig:workflow}
\end{figure*}

Despite these challenges, conventional surface-based registration continues to rely on manual procedures. For the paired-point
registration, the operator picks anatomical landmarks such as the nasion on the MRI and then uses a tracked stylus to locate the corresponding points on the subject’s head, a process known as digitization. A few tens of additional scalp points are then digitized to refine the result
by surface registration with the Iterative Closest Point (ICP) algorithm \cite{park2017coloredicp}. The digitized points
are expressed relative to a reflective marker attached to the subject's head, which later serves
as the reference for contagiously tracking the head. This manual co-registration process is prone to errors and can account for up to 30\% of a TMS session. Markerless neuronavigation systems eliminate the need for manual co-registration by using cameras to continuously track head position and align reconstructed surface points or dense depth maps with MRI or CT images on a frame-by-frame basis \cite{wang2025miccai,matsuda2023marle}. Such systems require a continuous, unobstructed view of the head, which may be compromised by the TMS coil or robotic arm during stimulation. Furthermore, dense surface registration is computationally demanding, introducing processing delays that limit real-time tracking performance. 
To eliminate the errors and time associated with manual co-registration while preserving the speed and robustness of marker-based tracking, we propose automating only the co-registration step while retaining the optical marker for subsequent head tracking (Fig.~\ref{fig:workflow}b): this approach requires accurate camera-based measurements only during initial registration, leaving the conventional neuronavigation workflow otherwise unchanged. 

As shown in Fig.~\ref{fig:workflow}(a,c), we propose an automatic registration workflow that replaces manual stylus digitization with
multi-view RGB-D imaging to capture the head surface and register it to the MRI-derived skin mesh. The proposed workflow also refines the extrinsic parameters of the cameras using the reconstructed head surface to correct residual misalignment between cameras. 
Using this method, we assessed the resulting TMS target localization error near the motor cortex through simulations based on the framework of Nieminen et al. \cite{nieminen2022accuracy}, and validated registration accuracy using both a linear-stage phantom and a human subject. \vspace{-8pt}

\section{Method}
\label{sec:method}

\noindent With the MRI, camera, tracker and head-marker frames denoted $I$, $C$, $T$ and $M$, respectively, let ${}^{A}\mathbf{T}_{B}\in SE(3)$ denote the rigid transformation from frame $B$ to frame $A$. The
RGB-D registration ${}^{C}\mathbf{T}_{I}$ replaces the stylus result as
${}^{M}\mathbf{T}_{I} = ({}^{T}\mathbf{T}_{M})^{-1}\,{}^{T}\mathbf{T}_{C}\,{}^{C}\mathbf{T}_{I}$,
using a one-time camera-to-tracker calibration and the pose of the reflective marker at
capture. Once the registration is established, the rest of the neuronavigation workflow is the
same as in conventional systems \cite{liu2025imageguided}.

Three hardware-synchronized RGB-D cameras (Orbbec Astra~2, 1280$\times$720, depth aligned to
color) are mounted on an aluminium frame in front of the head and record at $\sim$2.5 Hz. In each frame, the foundation model Sapiens2-1B \cite{khirodkar2026sapiens2}
segments the head and detects facial landmarks, and the masked depth is back-projected with
the factory intrinsics.

The camera extrinsics are obtained with Kalibr \cite{furgale2013kalibr}, and the camera rig is then calibrated to the
optical tracking system (OTS). Residual errors in camera position and orientation (extrinsic calibration) were corrected through a refinement process that adjusts the alignment between cameras using colored iterative closest point (ICP) registration
\cite{park2017coloredicp}. This process was restricted to regions within 3.5 \,cm of anatomical landmarks, where local surface curvature provides stronger geometric constraints for accurate alignment. A refinement is accepted only if the median
point-to-surface distance along the mesh normal decreases for every camera.

The three point clouds are fused in the rig frame and registered to the mesh by robust
point-to-plane ICP \cite{chen1992p2pl}. Instead of using manually selected landmarks as in the conventional stylus workflow \cite{liu2025imageguided}, we initialize surface ICP with landmarks automatically detected by Sapiens2-1B in RGB images. The detected landmarks are lifted to 3D using factory color-to-depth extrinsic matrices. 

\section{Experiments}
\label{sec:exp}
\noindent\textbf{Real world experiment setup.} Fig.\ref{fig:workflow}a shows the experimental setup for human and phantom experiments, where the subject or the phantom is sitting in front of the camera rig and has an optically tracked reflective marker attached to the side of the head. For human recordings, we asked the subject to look straight ahead and keep the head still for 8-10 seconds, with 3 repetitions. The data collected for the human subject is shown on Fig.\ref{fig:workflow}b. To measure tracking accuracy, the phantom was recorded at two stage
positions 125.00\,mm apart with no rotation. The relative transform between the two
registrations must then be a pure 125.00\,mm translation. We report its error at the phantom's
surface centroid and its residual rotation. This tests ${}^{C}\mathbf{T}_{I}$ without a tracker in the loop.

\noindent\textbf{Simulation setup.} To compare our method with purely markerless tracking, we
follow the simulation of Nieminen et al. \cite{nieminen2022accuracy} and evaluate registration
by the error at motor-cortex targets rather than by its surface residual. The human subject's
MRI head mesh is placed at an empirically selected pose, and depth is rendered from the three
calibrated cameras by ray casting, with a per-pixel guassian noise (mean 0 mm, SD 1 mm). Each trial moves the head smoothly about its centre over 30
frames (median maximum 18$^\circ$ and 31\,mm). During the middle 10 frames, 80\% of the point cloud
is removed on one side of a random plane to mimic occlusion by the coil, robot or operator.
In addition to depth noise, each camera receives per-frame errors following the sensor noise
profile measured on the real recordings. Each registration starts from the true pose perturbed
by 2\,mm/2$^\circ$. We compared two approaches: markerless tracking, in which head-to-MRI registration is performed independently for each camera frame, and our proposed method, which combines initial registration with OTS measurements.  In our proposed method, the head is registered using the first five frames. The five registrations are then averaged to obtain a single reference registration, which remains fixed while subsequent head movements are tracked by the OTS. Target localization error is quantified as the mean Euclidean distance between the estimated and true positions of 25 targets distributed across the motor cortex.

\noindent\textbf{Phantom accuracy.} Registration with camera extrinsic refinement recovered the 125 mm translation and the applied rotation with errors of 1.7\,mm and 1.2$^\circ$, respectively. Across the entire phantom surface, the displacement error has a median of 1.7\,mm and a maximum of 3.5\,mm. This is in the range simulated for stylus-based head-to-MRI registration in TMS (1.5--1.9\,mm \cite{nieminen2022accuracy}). Without camera extrinsic refinement, robust ICP yielded translation and rotation errors of 2.8\,mm/2.6$^\circ$, respectively, largely because camera misalignment caused excessive rejection of point cloud data. Consequently, only 9--14\% of the points were retained for registration, compared with 57--79\% after refinement.

\begin{figure}[t]
\centering
\includegraphics[width=\linewidth]{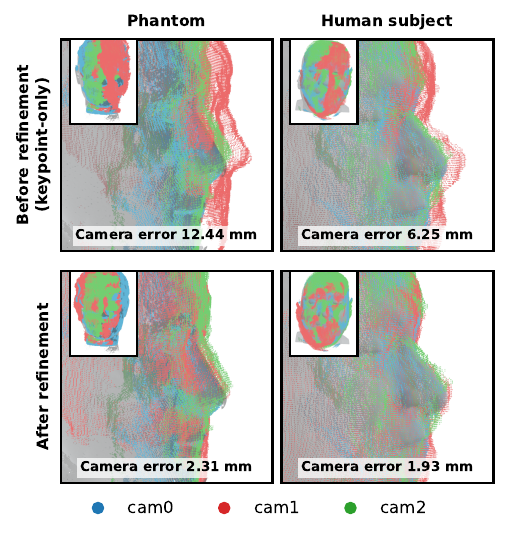}
\caption{Registered points, colored by camera, over the MRI mesh with the keypoint (landmark)-only
registration (top) and the refined registration (bottom). Gray model: skin mesh reconstructed from MRI (human subject) or 3D scanner (phantom).}
\label{fig:calib}
\end{figure}

\noindent\textbf{Surface residual error and repeatability.} Registration repeatability was assessed by measuring the variability of individual frame-based registrations relative to their robust mean, an average that minimizes the influence of outliers. 
Table~\ref{tab:calib} lists the surface
residual before and after calibration refinement and the registration repeatability under the
refined calibration. The refinement reduces the surface residual from 6--12\,mm to
1.5--2.3\,mm on the phantom and on all three human-subject recordings (Fig.~\ref{fig:calib}). Jitter was measured at the center of the registered
head model over 10 seconds. Although slightly higher than on the phantom, the jitter on the
human recordings stayed in an acceptable range, indicating that the workflow is robust.

\begin{table}[t]
\centering
\caption{Registration repeatability was quantified as the median variation in alignment across individual frames following camera calibration refinement. Surface residual error was measured before and after refinement as the median distance between registered points from the most misaligned camera and the MRI-derived skin mesh.}
\label{tab:calib}
\vspace{3pt}
\small
\setlength{\tabcolsep}{3pt}
\begin{tabular}{lccc}
\toprule
Recording & Jitter (deg) & Jitter (mm) & Surf. res. (mm) \\
\midrule
Phantom, rec.~1 & 0.94 & 0.52 & 12.4 $\rightarrow$ 2.3 \\
Phantom, rec.~2 & 0.40 & 0.29 & 10.4 $\rightarrow$ 1.5 \\
Human subject, rec.~1 & 0.98 & 1.07 & 6.2 $\rightarrow$ 1.9 \\
Human subject, rec.~2 & 0.93 & 1.15 & 6.1 $\rightarrow$ 1.9 \\
Human subject, rec.~3 & 1.16 & 1.12 & 6.3 $\rightarrow$ 1.9 \\
\bottomrule
\end{tabular}
\end{table}

\begin{figure}[ht]
\centering
\includegraphics[width=\linewidth]{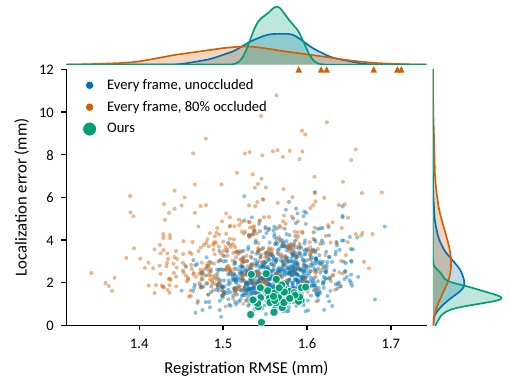}
\caption{Simulated registration RMSE against localization error at 25 motor cortex targets projected on the scalp, with
marginal density distributions. Each point represents an individual frame registration (camera-only tracking) or a trial (30 frames in our method). Occluded
frames have 80\% of the point cloud hidden; Triangles mark occluded registrations with localization errors exceeding 12\,mm, reaching a maximum of 23\,mm.}
\label{fig:sim}
\end{figure}

\noindent\textbf{Simulated target localization.} Our method achieved greater accuracy for cortical target localization than frame-by-frame registration, with a mean error of 1.42 mm (95th percentile: 2.37 mm) in unoccluded frames, compared with 2.40 mm (95th percentile: 4.22 mm) for the frame-by-frame approach.
Averaging the initial registration frames reduced errors, while subsequent optical tracking avoids fluctuations in target localization caused by independently registering each camera frame, reducing within-trial SD from 1.28 mm to 0.25 mm. With 80\% of the head occluded, the mean target localization error of frame-by-frame registration increased to 3.80 mm (95th percentile: 8.0 mm; maximum: 23 mm), whereas our method remained unaffected (1.36 mm). Eliminating calibration error further reduced our method’s localization error to 1.10 mm, while tracker noise of 0.2 mm and 0.1° added approximately 0.1 mm. ICP root mean square error (RMSE) showed little correlation with target localization error
(Fig.~\ref{fig:sim}; Spearman $\rho=0.08$), indicating that substantial targeting errors can occur despite seemingly acceptable registration accuracy. 

\noindent\textbf{Registration time.} On 16 frames from the phantom and human-subject
recordings, the detected landmarks initialized ICP successfully on every frame in under
0.1\,ms, whereas manual initialization took 4.53\,min on average with a higher pointwise
error (proposed: 2.93\,mm; manual: 5.01\,mm). The surface-based registration stage of our
method takes $143 \pm 25$\,ms per registration, far faster than the conventional manual
method, which took 18.76\,min on average over three separate TMS sessions with a duration of 60 minutes.

\section{Conclusion and limitations}
\label{sec:conc}

We propose  an automated, contactless head-to-MRI registration method using multi-view RGB-D imaging to replace manual stylus digitization while retaining optical marker-based head tracking.
The registration method recovered a 125\,mm phantom displacement within 1.7\,mm/1.2$^\circ$. Simulations demonstrated that our method provides greater accuracy and repeatability and is less susceptible to occlusion than camera-only (markerless) tracking. Since the method does not rely on human operator, the registration can be automatically repeated if reflective markers are displaced with respect to the head. 
% The study is limited to one phantom and one
% human subject; the accuracy of the rig-to-tracker calibration and of the full chain to the head
% marker has not yet been measured; and target localization accuracy has not yet been compared
% directly with stylus digitization. In the future, we will roll out a tracker-integrated, multi-subject protocol to compare stylus registration and our proposed method using an end-to-end target localization metric in real-world TMS sessions.

While the initial phantom and human-subject experiments demonstrate the feasibility and effectiveness of our approach, further validation is needed to establish its end-to-end performance. Future work will involve a tracker-integrated, multi-subject evaluation of TMS target localization accuracy, including a direct comparison with conventional stylus-based registration.

\section{Compliance with ethical standards}
\label{sec:ethics}
The study protocol was reviewed and approved by the Institutional Review Board (IRB) of the
Johns Hopkins University School of Medicine (Protocol number: NA\_00032707). All human data in
this study are from the authors themselves, who consented to their use.

\section{Acknowledgments}
\label{sec:ack}
This work was partially supported by the National Institutes of Health (R01DC018815 and
R01AR080315). The authors have no relevant financial or non-financial interests to disclose.
The authors acknowledged the use of AI in code implementation and manuscript proofreading; the authors reviewed and take responsibility for the content.

\bibliographystyle{IEEEbib}
\bibliography{refs}

\end{document}